\documentclass[letterpaper,10pt,conference]{ieeeconf}

\IEEEoverridecommandlockouts
\usepackage[T1]{fontenc}
\usepackage[utf8]{inputenc}
\usepackage{times}
\usepackage{amsmath,amssymb}
\usepackage{graphicx}
\usepackage{booktabs}
\usepackage{array,tabularx}
\usepackage{makecell}
\usepackage{threeparttable}
\usepackage{pifont}
\usepackage{microtype}
\usepackage[nocompress]{cite}
\usepackage{url}
\usepackage{multirow}
\makeatletter
\let\NAT@parse\undefined
\makeatother
\usepackage[hidelinks]{hyperref}

\newcommand{\fbcheck}{\ding{51}}
\newcommand{\fbcross}{\ding{55}}
\newcommand{\fbpart}{\ensuremath{\circ}}

\hypersetup{
    pdftitle={ForceLab: A Benchmark for Exploring Force Integration in Contact-Rich Manipulation},
    pdfsubject={A Benchmark for Exploring Force Integration in Contact-Rich Manipulation},
    pdfkeywords={force-aware manipulation, contact-rich manipulation, benchmark}
}

\title{\LARGE\bf
ForceLab: A Benchmark for Exploring Force Integration in Contact-Rich Manipulation
}

\IEEEoverridecommandlockouts

\author{Linqi Han$^{*}$, Yifu Yuan$^{*,\dagger}$, Yaoting Huang, Shuoheng Zhang, Xianze Yao, Jiarui He,\\
Chengwen Li, Pengyi Li, Hongyao Tang, Yan Zheng, and Jianye Hao$^{\dagger}$%
\thanks{$^{*}$Equal contribution. $^{\dagger}$Corresponding authors.}%
\thanks{All authors are with Tianjin University, Tianjin, China (e-mail: \texttt{\{linqihan, yuanyf, jianye.hao\}@tju.edu.cn}).}%
}

\begin{document}
\bstctlcite{ForceLabBST}
\maketitle
\thispagestyle{empty}
\pagestyle{empty}

\begin{abstract}
Force/torque feedback complements vision and helps robots regulate contact in manipulation. Yet varying observation and control settings across studies hinder comparing policy force integration. We introduce \textbf{ForceLab}, an eight-task simulation benchmark spanning stable holding, contact sensing and regulation, constrained assembly, and sustained sliding contact. It unifies visual, force/torque, and action interfaces with matched demonstrations, training budgets, and evaluation. We compare force encoding and fusion architectures and study the role of force history. On four representative tasks, force-aware mixture-of-experts fusion yields the highest mean success and best contact-process metrics. With a fixed architecture, multi-step force inputs boost eight-task mean success by 11.50 percentage points (pp) over a single step. For Diffusion Policy, a vision--action policy, and GR00T N1.7, a vision--language--action model, this setup raises eight-task mean success by 24.38 and 23.50 pp over force-free baselines, respectively. Our findings guide force-aware policy design, and ForceLab offers a reusable testbed to explore and evaluate force integration under diverse contact conditions. The benchmark and code are publicly available at \url{https://github.com/Linqi-Han/ForceLab}.
\end{abstract}
\section{Introduction}
\label{sec:introduction}

Contact-rich manipulation requires robots to adapt to contact changes. Vision alone often cannot reveal whether a part has jammed during insertion or whether it presses too hard while wiping. Six-axis end-effector force/torque feedback measures interaction loads directly, complementing vision and proprioception~\cite{favla,lift,wrenchact}. However, existing force-aware policies use different feedback signals and are often evaluated on different platforms. FoAR and ForceVLA use six-axis end-effector force/torque feedback~\cite{foar,forcevla}, while TA-VLA uses joint torques~\cite{tavla} and RDP uses 3D tactile deformation fields~\cite{rdp}. Differences in observations, tasks, and control settings make it difficult to isolate the effects of force/torque encoding, multimodal fusion, and input history on policy performance. Comparing these design choices requires common tasks and interfaces, with matched demonstrations, training budgets, and evaluation conditions.

Simulation supports such comparisons by letting researchers hold the robot, observation and action interfaces, and evaluation conditions fixed. Existing benchmarks serve different purposes (Table~\ref{tab:benchmark_comparison}). RLBench and RoboCasa support visuomotor evaluation~\cite{rlbench,robocasa}, and ManiFeel and UniVTAC study policies using tactile observations~\cite{manifeel,univtac}. AugInsert studies the robustness of visual--force policies on insertion tasks~\cite{auginsert}. This motivates a simulation benchmark for comparing force/torque integration designs under matched conditions across a wider range of tasks and contact conditions.

\begin{table}[!t]
    \caption{Comparison of manipulation benchmarks.
    \protect\fbcheck~Provided, \protect\fbpart~Limited, \protect\fbcross~Not specified.}
    \label{tab:benchmark_comparison}
    \centering
    \footnotesize
    \setlength{\tabcolsep}{2pt}
    \renewcommand{\arraystretch}{1.08}
    \begin{tabular*}{\columnwidth}{@{\extracolsep{\fill}}llcccc@{}}
        \toprule
        Type &
        Benchmark &
        \makecell{Contact-Based\\Task Taxonomy} &
        \makecell{6D Wrench\\Demos} &
        \makecell{Phase\\Labels} &
        \makecell{Process\\Metrics} \\
        \midrule
        \multirow{2}{*}{Vision}
        & ManiSkill & \fbcross & \fbcross & \fbcross & \fbcross \\
        & RoboCasa & \fbcross & \fbcross & \fbpart & \fbcross \\
        \midrule
        \multirow{2}{*}{Tactile}
        & ManiFeel & \fbpart & \fbcross & \fbcross & \fbcross \\
        & UniVTAC & \fbcross & \fbcross & \fbcross & \fbcross \\
        \midrule
        \multirow{3}{*}{\makecell[l]{Force/\\Torque}}
        & AugInsert & \fbcross & \fbcheck & \fbcross & \fbcross \\
        & IMBench & \fbcross & \fbcheck & \fbcross & \fbcross \\
        & \textbf{ForceLab (ours)} & \textbf{\fbcheck} & \textbf{\fbcheck} & \textbf{\fbcheck} & \textbf{\fbcheck} \\
        \bottomrule
    \end{tabular*}
\end{table}

We introduce \textbf{ForceLab}, a simulation benchmark for studying force integration in contact-rich manipulation. Built on ManiSkill~\cite{maniskill3} with a Franka Panda arm, ForceLab includes eight tasks spanning stable holding, contact sensing and regulation, constrained assembly, and sustained sliding contact. These tasks use hidden constraints, differences in object mass, assembly offsets, and surface compliance to probe how policies respond to different contact conditions. ForceLab provides common interfaces for visual, proprioceptive, and force/torque observations and for actions. We measure success rates across all eight tasks and assess contact behavior on each task using task-specific diagnostics: safe lifting rate, grasp-and-lift rate, stamping completion, zone selection accuracy, constrained-ring progress, maximum insertion depth, damage rate, and safe erasing fraction.

\begin{figure*}[t]
    \centering
    \includegraphics[width=\textwidth]{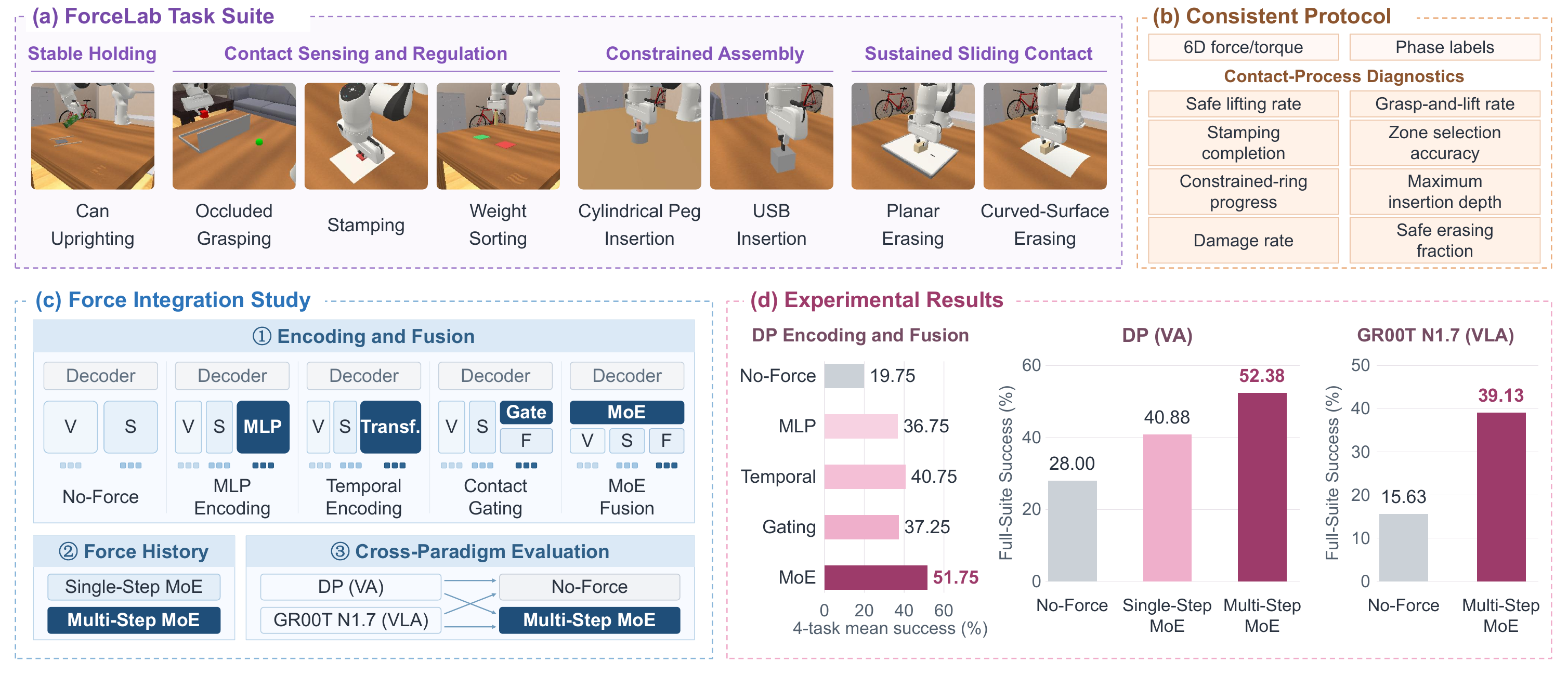}
    \caption{Overview of ForceLab.
    (a) Eight manipulation tasks spanning four interaction categories.
    (b) A consistent protocol with six-axis force/torque measurements, phase annotations, and task-specific contact-process diagnostics.
    (c) Design studies of force encoding and fusion, force history length, and cross-paradigm evaluation using DP and GR00T N1.7. V, S, and F denote visual, state, and force encoders, respectively.
    (d) Mean task success rates across force integration designs, force history lengths, and policy paradigms.}

    \label{fig:overview}
\end{figure*}

We first use Diffusion Policy (DP)~\cite{diffusionpolicy} to compare force/torque encoding and fusion designs with a baseline without force/torque feedback on four representative tasks. We then fix the fusion architecture with the highest mean success rate and compare single-step and multi-step force/torque inputs on all eight tasks. Finally, we evaluate the selected configuration on the full task suite with two backbones: the vision--action (VA) policy DP and the vision--language--action (VLA) model GR00T N1.7~\cite{grootn17}. The experiments yield three main takeaways.
\ding{172}~\textbf{The choice of force integration design affects policy performance.} We compare four designs on four representative tasks: MLP encoding, temporal encoding, contact gating, and cross-modal mixture-of-experts (MoE) fusion. The comparison also includes a baseline without force/torque feedback. MoE fusion achieves the highest mean success rate and the best results on the contact-process diagnostics.
\ding{173}~\textbf{Force/torque history can improve task success.} With MoE fusion fixed, multi-step force/torque inputs improve mean success across all eight tasks by 11.50 percentage points over single-step inputs.
\ding{174}~\textbf{The selected configuration improves both the VA and VLA models.} MoE fusion with multi-step force/torque inputs raises mean success across all eight tasks by 24.38 percentage points for DP and 23.50 percentage points for GR00T N1.7 over their respective baselines without force/torque feedback.

Our contributions are as follows.

\begin{itemize}
    \item[\ding{172}] \textbf{A benchmark for studying force integration.} ForceLab provides eight manipulation tasks spanning four types of contact, with common observation and action interfaces and an evaluation protocol for controlled comparisons of policy designs.
    \item[\ding{173}] \textbf{A systematic comparison of design choices.} Under matched tasks, demonstrations, and training conditions, we use success rates and contact-process metrics to compare force/torque encoding, fusion, and input history.
    \item[\ding{174}] \textbf{Design guidance and a reusable testbed.} We benchmark the selected configuration on representative VA and VLA policies and report how its performance gains vary across tasks. Future studies can reuse ForceLab's tasks, observation interfaces, and evaluation protocol to compare new force integration methods.

\end{itemize}

\section{Related Work}

\label{sec:related_work}

\subsection{Force-Aware Policies for Contact-Rich Manipulation}

\label{subsec:force_policies}

VA and VLA policies~\cite{diffusionpolicy,pi0} generalize well across diverse manipulation skills, yet they often struggle in contact-rich manipulation where vision alone cannot resolve physical contact states, making six-axis end-effector force/torque feedback an essential complement. Recent studies explore integrating force/torque feedback through diverse encoding, fusion, and temporal architectures~\cite{fmvla}, but they differ markedly across their visual, proprioceptive, and force/torque observation modalities. For visual inputs, prior works vary across single-view RGB cameras~\cite{rdp}, multi-view third-person and wrist-mounted RGB cameras~\cite{forcevla}, egocentric views~\cite{opt2vla}, 3D point clouds~\cite{foar}, and 3D keypoints~\cite{feeltheforce}. For proprioception, policies condition on state representations ranging from Cartesian end-effector poses~\cite{forceflow} to joint positions and velocities~\cite{opt2vla} or whole-body kinematic states~\cite{fwbcvla}. For force/torque feedback, existing methods rely on distinct signals—including six-axis end-effector wrenches~\cite{favla}, joint torques~\cite{tavla}, gripper motor currents~\cite{mimvla}, and tactile--force signals~\cite{tafvla}—often paired with specialized control interfaces~\cite{taoforce}. Because these modalities and experimental settings vary simultaneously across studies, it remains difficult to isolate and fairly compare the effects of force encoding, multimodal fusion, and input history under matched conditions.

\begin{figure*}[t]
    \centering
    \includegraphics[width=0.8\textwidth]{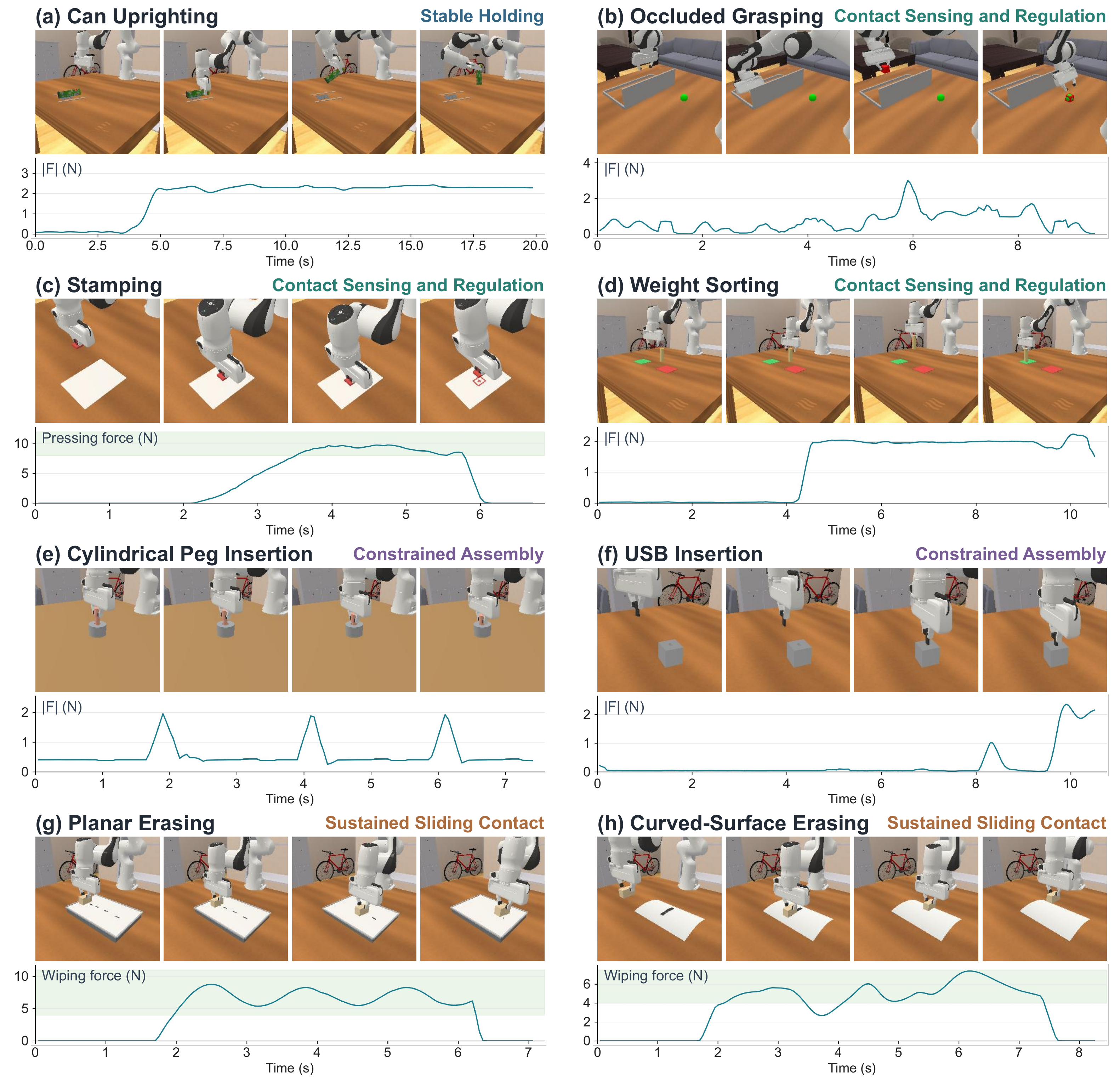}
    \caption{Representative execution sequences and corresponding force traces for the eight ForceLab tasks. The panels show (a)~Can Uprighting, (b)~Occluded Grasping, (c)~Stamping, (d)~Weight Sorting, (e)~Cylindrical Peg Insertion, (f)~USB Insertion, (g)~Planar Erasing, and (h)~Curved-Surface Erasing. The upper part of each panel shows four frames in chronological order from left to right, and the lower part shows the corresponding force over time. The green shaded bands indicate the target force ranges for pressing in Stamping and wiping in Planar Erasing and Curved-Surface Erasing.}

    \label{fig:tasks}
\end{figure*}

\subsection{Benchmarks for Contact-Rich Manipulation}
\label{subsec:benchmarks}
Simulation environments provide a controlled foundation for fair comparisons by holding the robot, observation and action interfaces, and evaluation conditions fixed.
General benchmarks such as robosuite~\cite{robosuite}, RLBench~\cite{rlbench}, ManiSkill~\cite{maniskill3}, LIBERO~\cite{libero}, CALVIN~\cite{calvin}, and RoboCasa~\cite{robocasa} focus on skill generalization and long-horizon execution, but mainly rely on vision and proprioception without force/torque feedback to capture physical contact loads.
Visuotactile platforms and benchmarks, including TacSL~\cite{tacsl}, ManiFeel~\cite{manifeel}, UniVTAC~\cite{univtac}, and SoftVTBench~\cite{softvtbench}, capture local contact geometry and surface deformation rather than the global resultant wrist wrenches required to resolve net tool loads, off-axis assembly jamming torques, or sustained sliding forces.
Existing force-feedback benchmarks remain limited in task scope or process evaluation. Tabero~\cite{tabero} is restricted to gentle contact rather than diverse regimes like constrained assembly and sustained sliding; AugInsert~\cite{auginsert} targets single peg-insertion tasks without phase labels or process diagnostics; and IMBench~\cite{imbench} provides wrist wrench data for physical reasoning without a contact-regime taxonomy, contact-process metrics, or force-aware policy evaluations.

\section{ForceLab Benchmark}
\label{sec:benchmark}

\subsection{Benchmark Design}
\label{sec:benchmark_design}
ForceLab uses ManiSkill~\cite{maniskill3} to simulate eight manipulation tasks with a Franka Panda arm across four categories of physical interaction, namely stable holding, contact sensing and regulation, constrained assembly, and sustained sliding contact.
All tasks share the same underlying controllers, observation and action interfaces, and evaluation protocols to support controlled comparisons across policy designs.
For each task, rules based on expert controller stages or simulator signals such as grasp status and contact force identify interaction steps as positive examples for training the contact gate and distinguish precontact steps from background motion where applicable.
Alongside task success, ForceLab reports eight contact diagnostics covering safe lifting rate, grasp and lift rate, stamping completion, zone selection accuracy, progress through constrained rings, maximum insertion depth, damage rate, and safe erasing fraction.
Figure~\ref{fig:overview} shows the overall benchmark design.

\subsection{Observation and Action Spaces}
\label{sec:observation_action}
All tasks operate at a control frequency of 20~Hz, and configurations with and without force/torque feedback share identical visual, proprioceptive, and action interfaces. At time step $t$, the single-step observations for the no-force and force-aware configurations are defined as
\begin{equation}
\label{eq:observations}
o_t^{\mathrm{base}} = \{I_t,\mathbf{s}_t\},
\qquad
o_t^{\mathrm{force}} = \{I_t,\mathbf{s}_t,\mathbf{w}_t\}.
\end{equation}
The visual input $I_t\in\mathbb{R}^{224\times224\times3}$ is an RGB image captured from a fixed, task-specific third-person camera. The proprioceptive state $\mathbf{s}_t=[\mathbf{q}_t^\top,\dot{\mathbf{q}}_t^\top]^\top\in\mathbb{R}^{18}$ concatenates joint positions $\mathbf{q}_t\in\mathbb{R}^{9}$ and velocities $\dot{\mathbf{q}}_t\in\mathbb{R}^{9}$ across the seven arm joints and two gripper finger joints. The six-axis wrist wrench expressed in the tool center point (TCP) frame is given by $\mathbf{w}_t=[\mathbf{f}_t^\top,\boldsymbol{\tau}_t^\top]^\top\in\mathbb{R}^{6}$, consisting of three-axis forces $\mathbf{f}_t\in\mathbb{R}^{3}$ and torques $\boldsymbol{\tau}_t\in\mathbb{R}^{3}$.

Policies condition on the most recent $L$ visual and proprioceptive observations together with a force/torque history window comprising the $H$ most recent wrench measurements, including the current step $t$:
\begin{equation}
\label{eq:force_history}
W_t=
\left[
\mathbf{w}_{t-H+1},\ldots,\mathbf{w}_t
\right]^\top
\in\mathbb{R}^{H\times6}.
\end{equation}
All configurations output a shared normalized seven-dimensional action representation:
\begin{equation}
\label{eq:action}
\mathbf{a}_t=
\begin{bmatrix}
\Delta\mathbf{x}_t^\top &
\Delta\boldsymbol{\theta}_t^\top &
g_t^{\mathrm{cmd}}
\end{bmatrix}^{\top}
\in[-1,1]^7,
\end{equation}
where $\Delta\mathbf{x}_t\in[-1,1]^3$ and $\Delta\boldsymbol{\theta}_t\in[-1,1]^3$ denote incremental TCP translation and rotation commands, and $g_t^{\mathrm{cmd}}\in[-1,1]$ specifies the normalized gripper position command.

\subsection{Task Design}
\label{sec:task_design}
ForceLab contains eight tasks spanning four major contact regimes that probe distinct physical interaction demands: load regulation during holding, contact sensing and force regulation, alignment under geometric constraints, and normal-force maintenance during sustained sliding. Figure~\ref{fig:tasks} and the accompanying video illustrate representative task rollouts.

\smallskip
\noindent\textbf{Stable Holding.}
This category requires maintaining grasp stability and regulating interaction loads during object manipulation. In \textbf{Can Uprighting}, the robot lifts a can subject to a hidden guiding constraint, reorients it to an upright pose, and maintains a secure grasp without inducing excessive interaction forces or object damage.

\smallskip
\noindent\textbf{Contact Sensing and Regulation.}
This category focuses on inferring physical states and properties from contact feedback and regulating interaction forces. In \textbf{Occluded Grasping}, the robot locates and grasps an occluded cube behind a wall by distinguishing target object contact from collisions with surrounding structures, then carries it over the wall into a visible target region. In \textbf{Stamping}, the robot grasps a stamp, aligns it with a target area on paper, and presses downward, maintaining valid geometric contact and a normal force within a prescribed range for a sufficient duration, and continuing to hold stable pressure for a period after imprint formation without damage. In \textbf{Weight Sorting}, the robot lifts visually identical objects of varying masses and uses force feedback during lifting to infer their weight classes and sort them into corresponding target regions.

\smallskip
\noindent\textbf{Constrained Assembly.}
This category requires coordinating alignment and motion under geometric constraints while regulating contact loads. In \textbf{Cylindrical Peg Insertion}, the robot inserts a pre-grasped peg sequentially through three misaligned internal rings and holds a steady pose, relying on reaction forces for alignment correction and insertion-progress estimation. In \textbf{USB Insertion}, the robot seats a USB plug into a recessed socket despite unobserved alignment offsets and internal socket compliance, regulating alignment and insertion force while preventing excessive contact loads.

\smallskip
\noindent\textbf{Sustained Sliding Contact.}
This category requires regulating normal force and maintaining continuous surface contact during tangential motion. In \textbf{Planar Erasing}, the robot wipes an eraser across a planar surface despite variations in support compliance and surface motion, maintaining sufficient normal force and continuous contact to clear marks without surface damage. In \textbf{Curved-Surface Erasing}, the robot moves a cleaning tool along a curved surface to remove stains, adapting to local surface curvature and unobserved pad compliance while regulating normal force.

\subsection{Contact-Process Diagnostics}
\label{sec:contact_diagnostics}
In addition to task success rates across all eight tasks, ForceLab defines a task-specific contact-process diagnostic for each task to evaluate how policies regulate physical interaction during execution. $N$ denotes the number of evaluation episodes per task and policy.

\smallskip
\noindent\textbf{Safe lifting rate.}
In the Can Uprighting task, we measure whether the can is lifted free of the hidden guiding force without lifting-stage damage:
\begin{equation}
    \bar{m}_{\mathrm{lift}}
    = \frac{1}{N}\sum_{i=1}^{N}
    \bigl(I_{\mathrm{free},i}\land I_{\mathrm{safe},i}\bigr),
\end{equation}
where $I_{\mathrm{free},i},I_{\mathrm{safe},i}\in\{0,1\}$ indicate successful guiding-force disengagement and the absence of lifting-stage damage in episode $i$, respectively. The guiding force is disengaged once the can reaches the required vertical lift height while its horizontal deviation from the guiding path and angular deviation from its initial orientation remain below their thresholds. Lifting-stage damage is triggered if either the guiding-force magnitude or the angular deviation exceeds its threshold continuously for at least the prescribed duration.

\smallskip
\noindent\textbf{Grasp-and-lift rate.}
In the Occluded Grasping task, we measure whether the robot successfully grasps the occluded cube and lifts it to the required height:
\begin{equation}
    \bar{m}_{\mathrm{p}}
    = \frac{1}{N}\sum_{i=1}^{N}
    \max_{t}\,
    \mathbf{1}\!\left[
        G_i(t)=1
        \;\land\;
        z_i(t)\geq 16\,\mathrm{cm}
    \right],
\end{equation}
where, at timestep $t$ within episode $i$, $G_i(t)\in\{0,1\}$ indicates whether the cube is grasped and $z_i(t)$ denotes its center height above the tabletop.

\smallskip
\noindent\textbf{Stamping completion.}
In the Stamping task, we measure progress across effective pressing and stable pressure maintenance after imprint formation:
\begin{equation}
    \bar{m}_{\mathrm{s}}
    = \frac{1}{2N}\sum_{i=1}^{N}\left[
    \min\!\left(\frac{L_{\mathrm{p},i}}{12},1\right)
    +\min\!\left(\frac{L_{\mathrm{h},i}}{8},1\right)
    \right],
\end{equation}
where $L_{\mathrm{p},i}$ denotes the longest consecutive run of valid pressing steps in episode $i$, and $L_{\mathrm{h},i}$ denotes the longest consecutive run of valid pressure-maintenance steps after imprint formation. Each valid step requires proper contact geometry and stability with a normal force within $[8,12]\,\mathrm{N}$.

\smallskip
\noindent\textbf{Zone selection accuracy.}
In the Weight Sorting task, we measure whether the first target zone entered by the object matches its mass:
\begin{equation}
    A_{\mathrm{zone}}
    = \frac{1}{|\mathcal{S}|}\sum_{i\in\mathcal{S}}
    I_{\mathrm{correct},i},
\end{equation}
where $\mathcal{S}$ denotes the subset of evaluation episodes in which the object enters at least one target zone, and $I_{\mathrm{correct},i}\in\{0,1\}$ indicates whether the first zone entered in episode $i$ corresponds to the object's mass.

\smallskip
\noindent\textbf{Constrained-ring progress.}
In the Cylindrical Peg Insertion task, we measure the fraction of the three internal rings completely traversed within the wrist-force limit:
\begin{equation}
    \bar{m}_{\mathrm{ring}}
    = \frac{1}{N}\sum_{i=1}^{N}\frac{n_{\mathrm{ring},i}}{3},
\end{equation}
where $n_{\mathrm{ring},i}\in\{0,1,2,3\}$ counts the rings completely traversed in episode $i$ while the peg remains grasped, before the first step where the wrist-force magnitude exceeds $20\,\mathrm{N}$.

\smallskip
\noindent\textbf{Maximum insertion depth.}
In the USB Insertion task, we measure the maximum axial insertion depth achieved along the socket axis:
\begin{equation}
    \bar{d}_{\mathrm{USB}}
    = \frac{1}{N}\sum_{i=1}^{N}
    \max_{t\in\mathcal{T}_i}[d_i(t)]_+,
\end{equation}
where $d_i(t)$ is the axial depth of the plug tip relative to the socket entrance plane in episode $i$ at time $t$, $\mathcal{T}_i$ denotes the episode horizon, and $[x]_+=\max(x,0)$.

\smallskip
\noindent\textbf{Damage rate.}
In the Planar Erasing task, we measure whether excessive normal contact force $F_{i}(t)$ causes accumulated overload or a sustained impact via
\begin{equation}
    \bar{m}_{\mathrm{d}} = \frac{1}{N}\sum_{i=1}^{N} \mathbf{1}\!\left[ I_i > \tau_I \lor \ell_i \ge \tau_d \right],
\end{equation}
where $I_i = \int_0^{T_i} [F_i(t)-\tau_f]_+\,dt$ is the accumulated overload impulse and $\ell_i$ is the longest continuous duration in episode $i$ with $F_i(t)$ exceeding $22\,\mathrm{N}$, while $\tau_f$, $\tau_I$, and $\tau_d$ equal $11\,\mathrm{N}$, $0.45\,\mathrm{N\,s}$, and $0.02\,\mathrm{s}$, respectively.

\smallskip
\noindent\textbf{Safe erasing fraction.}
In the Curved-Surface Erasing task, we measure the maximum fraction of stain removed before the first surface damage event:
\begin{equation}
    \bar{m}_{\mathrm{safe}}
    = \frac{1}{N}\sum_{i=1}^{N}
    \max_{t<t_{\mathrm{damage},i}}
    \left[
        1-\frac{1}{5}\sum_{j=1}^{5}c_{i,j}(t)
    \right],
\end{equation}
where $c_{i,j}(t)\in[0,1]$ denotes the remaining concentration of stain $j\in\{1,\dots,5\}$ in episode $i$ at time $t$, which is initialized to $1$ and reaches $0$ upon complete removal, and $t_{\mathrm{damage},i}$ is the first step at which surface damage occurs.

\section{Policy Design Choices}
\label{sec:method}
\subsection{Policy Framework}
\label{sec:policy_framework}
To isolate the effects of force integration under matched conditions, we establish a standardized policy framework using DP as a shared VA backbone, keeping visual and proprioceptive encoders, action decoders, demonstrations, training budgets, and evaluation protocols identical across all variants. Within this framework, we investigate three core questions concerning whether to incorporate wrench feedback, how to encode and fuse it with visual and proprioceptive representations, and whether single-step or multi-step temporal force input is more effective. Specifically, we evaluate the five architectural configurations illustrated in Fig.~\ref{fig:overview}(c)\textcircled{1} under a fixed multi-step wrench window $W_t$ to address the first two questions, and vary the window length $H$ on the best-performing architecture to examine the third.

\subsection{Force Encoding and Fusion}
\label{sec:force_encoding_fusion}
\subsubsection{No-Force}
\label{sec:no_force}
No-Force conditions diffusion-based action generation on visual and proprioceptive observations without a wrench input branch, examining policy performance in the absence of force/torque feedback.

\subsubsection{MLP Encoding}
\label{sec:mlp_encoding}
MLP Encoding provides a direct approach for incorporating wrench history by flattening the historical sequence $W_t$ and projecting it through a multilayer perceptron:
\begin{equation}
\label{eq:mlp_encoding}
h_t^f=\mathrm{MLP}\left(\mathrm{vec}(W_t)\right).
\end{equation}
The resulting fixed-length force embedding $h_t^f$ is concatenated directly with visual and proprioceptive features before being passed to the conditioning encoder.

\subsubsection{Temporal Encoding}
\label{sec:temporal_encoding}
To explicitly capture temporal dependencies across consecutive contact measurements, Temporal Encoding projects each step in $W_t$ into a token sequence and processes it with a temporal Transformer:
\begin{equation}
\label{eq:temporal_encoding}
h_t^f=\mathrm{Pool}\left(
\mathrm{Transformer}\left(\phi(W_t)+P\right)
\right),
\end{equation}
where $\phi$ maps wrench measurements to token embeddings, $P$ adds positional encodings, and pooling aggregates the sequence into a force representation $h_t^f$ for multimodal fusion.

\subsubsection{Contact Gating}
\label{sec:contact_gating}
Contact Gating modulates force-history features according to an estimated contact probability so that noisy wrench signals are suppressed during free-space motion:
\begin{equation}
\label{eq:contact_gating}
\widetilde{h}_t^f=p_t^c h_t^f+
(1-p_t^c)h^{\emptyset},
\end{equation}
where $p_t^c$ denotes the predicted contact probability and $h^{\emptyset}$ is a learnable no-contact embedding. The gated representation $\widetilde{h}_t^f$ is then fused with visual and proprioceptive features.

\begin{table*}[t]
    \caption{Architecture comparison with DP on four representative tasks.
    All values are percentages. Arrows indicate metric direction,
    and best values in each column are in bold.}

    \label{tab:main_success}
    \centering
    \footnotesize
    \setlength{\tabcolsep}{3pt}
    \renewcommand{\arraystretch}{1.18}

    \begin{tabular*}{\textwidth}
        {@{\extracolsep{\fill}}l*{9}{c}@{}}
        \toprule
        & \multicolumn{2}{c}{Can Uprighting}
        & \multicolumn{2}{c}{Stamping}
        & \multicolumn{2}{c}{\makecell{Cylindrical Peg\\Insertion}}
        & \multicolumn{2}{c}{Planar Erasing}
        & \\

        \cmidrule(lr){2-3}
        \cmidrule(lr){4-5}
        \cmidrule(lr){6-7}
        \cmidrule(lr){8-9}

        Configuration
        & \makecell{Success\\rate $\uparrow$}
        & \makecell{Safe lifting\\rate $\uparrow$}
        & \makecell{Success\\rate $\uparrow$}
        & \makecell{Stamping\\completion $\uparrow$}
        & \makecell{Success\\rate $\uparrow$}
        & \makecell{Constrained-ring\\progress $\uparrow$}
        & \makecell{Success\\rate $\uparrow$}
        & \makecell{Damage\\rate $\downarrow$}
        & \makecell{Mean\\success $\uparrow$} \\

        \midrule

        No-Force
        & 18 & 48.00
        & 37 & 84.83
        & 18 & 49.67
        & 6 & 66.00
        & 19.75 \\

        MLP Encoding
        & 1 & 22.00
        & 29 & 80.81
        & 76 & 88.67
        & \textbf{41} & 34.00
        & 36.75 \\

        Temporal Encoding
        & 12 & 50.00
        & 45 & 86.79
        & 71 & 85.67
        & 35 & 31.00
        & 40.75 \\

        Contact Gating
        & 17 & 79.00
        & 34 & 74.79
        & 72 & 85.00
        & 26 & 34.00
        & 37.25 \\

        \addlinespace[2pt]

        MoE Fusion
        & \textbf{44} & \textbf{80.00}
        & \textbf{53} & \textbf{90.40}
        & \textbf{80} & \textbf{90.33}
        & 30 & \textbf{25.00}
        & \textbf{51.75} \\

        \bottomrule
    \end{tabular*}
\end{table*}

\begin{table*}[t]
    \caption{Task success rates (\%) across all eight tasks for DP and GR00T N1.7 models. Best results within each model group are in bold.}
    \label{tab:benchmark_results}
    \label{tab:temporal_ablation}
    \label{tab:cross_backbone}
    \centering
    \small
    \setlength{\tabcolsep}{2.5pt}
    \renewcommand{\arraystretch}{1.12}
    \begin{tabular}{@{}llccccccccc@{}}
        \toprule
        Model &
        Configuration &
        \makecell{Can\\Uprighting} &
        Stamping &
        \makecell{Cylindrical\\Peg Insertion} &
        \makecell{Planar\\Erasing} &
        \makecell{USB\\Insertion} &
        \makecell{Occluded\\Grasping} &
        \makecell{Curved-Surface\\Erasing} &
        \makecell{Weight\\Sorting} &
        Mean \\
        \midrule
        \multirow{3}{*}{\makecell[l]{DP\\(VA)}}
        & No-Force & 18 & 37 & 18 & 6 & 38 & 48 & 30 & 29 & 28.00 \\

        & Single-Step MoE & 23 & 40 & 69 & 25 & 45 & 44 & 12 & \textbf{69} & 40.88 \\

        & Multi-Step MoE & \textbf{44} & \textbf{53} & \textbf{80} & \textbf{30} & \textbf{59} & \textbf{62} & \textbf{42} & 49 & \textbf{52.38} \\

        \midrule
        \multirow{2}{*}{\makecell[l]{GR00T N1.7\\(VLA)}}
        & No-Force & 7 & 13 & 14 & 9 & 1 & 47 & 8 & 26 & 15.63 \\

        & Multi-Step MoE & \textbf{22} & \textbf{23} & \textbf{80} & \textbf{22} & \textbf{5} & \textbf{70} & \textbf{21} & \textbf{70} & \textbf{39.13} \\

        \bottomrule
    \end{tabular}
\end{table*}

\subsubsection{MoE Fusion}
\label{sec:moe_fusion}
MoE Fusion combines cross-modal self-attention with expert routing to adapt multimodal feature transformations across diverse contact states. A fusion Transformer first jointly attends over visual tokens $T_t^v$, proprioceptive tokens $T_t^s$, and multi-step wrench tokens $T_t^f$:
\begin{equation}
\label{eq:token_fusion}
z_t=\mathrm{Transformer}_{\mathrm{fusion}}
\left(
\mathrm{Concat}(T_t^v,T_t^s,T_t^f)
\right).
\end{equation}
An input-dependent router then computes a weighted combination of $K$ expert networks to produce the conditioning representation for the diffusion decoder:
\begin{equation}
\label{eq:moe_fusion}
h_t=\sum_{k=1}^{K}\alpha_{t,k}E_k(z_t),
\qquad
\sum_{k=1}^{K}\alpha_{t,k}=1,
\end{equation}
where $E_k$ denotes the $k$-th expert and $\alpha_{t,k}$ is the routing weight for expert $k$.

\subsection{Force History}
\label{sec:force_history_design}
To examine the role of temporal force context, we fix the best-performing fusion architecture from the architectural comparison and vary the wrench input window $H$ in Eq.~\eqref{eq:force_history}. We compare multi-step wrench inputs with $H>1$, which provide a sequence of consecutive measurements ending at the current time step $t$, against single-step inputs with $H=1$, which supply only the instantaneous measurement $\mathbf{w}_t$.

\section{Experiments}
\label{sec:experiments}
We use ForceLab to evaluate design choices for integrating six-axis end-effector force/torque feedback under matched conditions. We first compare force encoding and multimodal fusion architectures with DP~\cite{diffusionpolicy} on four representative tasks spanning the four interaction categories. Next, we hold the highest-performing fusion architecture fixed and compare single-step and multi-step force/torque inputs across all eight tasks. We then evaluate the selected configuration across the full eight-task suite on both the VA policy DP and the VLA model GR00T N1.7~\cite{grootn17}. Finally, we analyze the contact-process diagnostics and contact-force traces across all eight tasks to examine how force/torque integration shapes interaction.

\begin{figure*}[t]
    \centering
    \includegraphics[width=0.8\textwidth]{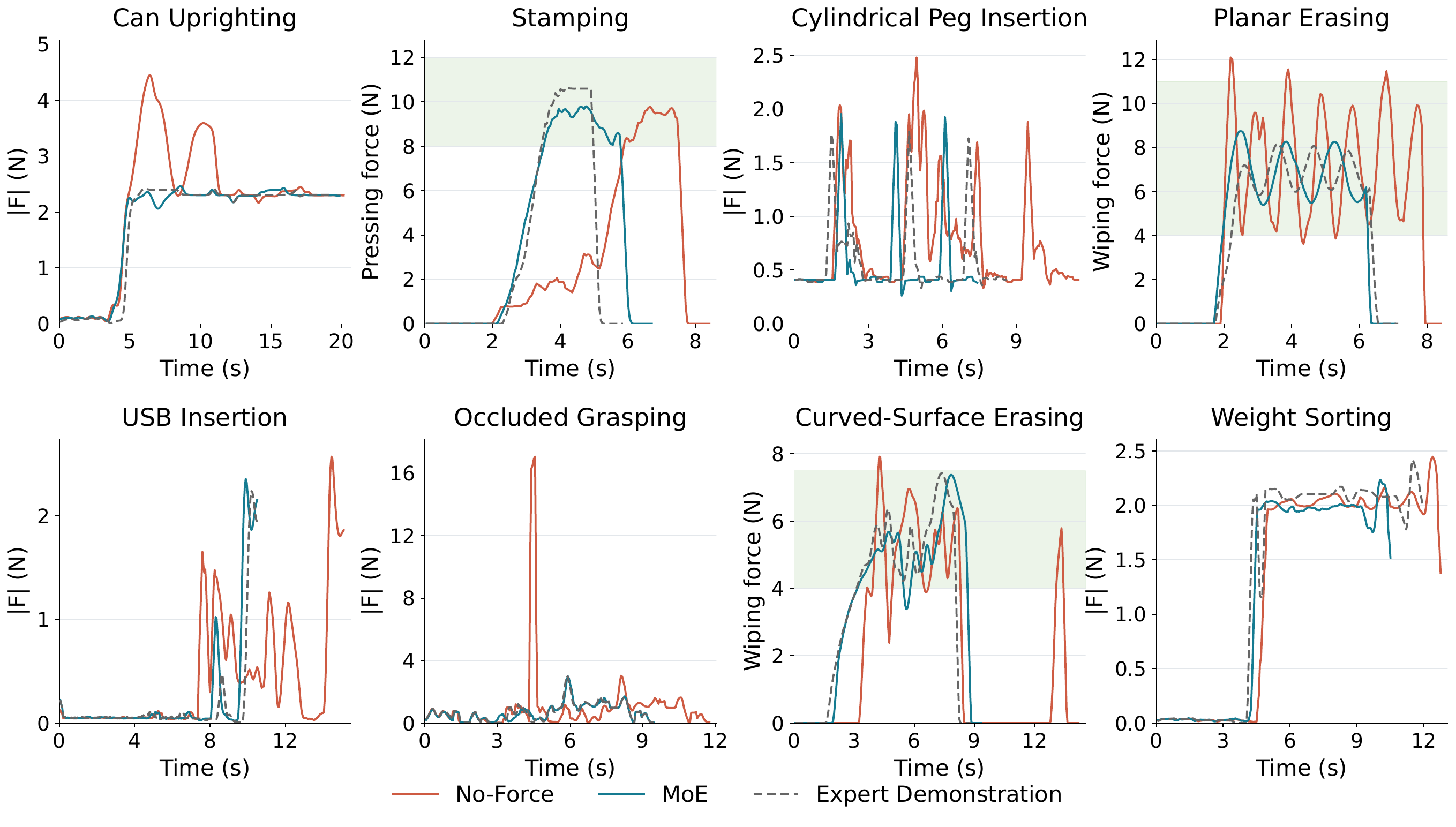}
    \caption{Representative contact-force traces across all eight ForceLab tasks from successful DP trajectories of the No-Force and MoE Fusion with multi-step force/torque inputs, alongside expert demonstrations. The light-green shaded bands indicate the prescribed safe target force ranges.}
    \label{fig:force_curves}
\end{figure*}

\begin{table*}[t]
    \caption{Contact-process diagnostics with DP across all eight ForceLab
    tasks. $\uparrow$ and $\downarrow$ indicate higher-is-better and lower-is-better metrics, respectively. Best results are in bold.}

    \label{tab:contact_diagnostics}
    \centering
    \scriptsize
    \setlength{\tabcolsep}{3.5pt}
    \renewcommand{\arraystretch}{1.15}

    \begin{tabular*}{\textwidth}
        {@{\extracolsep{\fill}}lcccccccc@{}}
        \toprule

        Configuration
        & \makecell{Safe lifting\\rate (\%) $\uparrow$}
        & \makecell{Stamping\\completion (\%) $\uparrow$}
        & \makecell{Grasp-and-lift\\rate (\%) $\uparrow$}
        & \makecell{Zone selection\\accuracy (\%) $\uparrow$}
        & \makecell{Constrained-ring\\progress (\%) $\uparrow$}
        & \makecell{Maximum insertion\\depth (mm) $\uparrow$}
        & \makecell{Damage\\rate (\%) $\downarrow$}
        & \makecell{Safe erasing\\fraction (\%) $\uparrow$} \\

        \midrule

        No-Force
        & 48.00
        & 84.83
        & 50.00
        & 64.44
        & 49.67
        & 4.91
        & 66.00
        & 74.79 \\

        Multi-Step MoE
        & \textbf{80.00}
        & \textbf{90.40}
        & \textbf{92.00}
        & \textbf{98.31}
        & \textbf{90.33}
        & \textbf{6.37}
        & \textbf{25.00}
        & \textbf{87.99} \\

        \bottomrule
    \end{tabular*}
\end{table*}

\subsection{Experimental Setup}
\label{sec:experimental_setup}
Each DP~\cite{diffusionpolicy} configuration is trained from scratch, whereas GR00T N1.7~\cite{grootn17} is fine-tuned from pretrained weights. We use 1,000 training demonstrations per task. Within each task and backbone, all compared configurations share identical demonstrations, visual and proprioceptive inputs, action spaces, training budgets, and simulator parameters. Each policy is evaluated across five random seeds with 20 episodes per seed under randomized initial poses. We report task success rates alongside the eight contact-process diagnostics to assess both task completion and physical contact regulation.

\subsection{Force Encoding and Fusion}
\label{sec:encoding_fusion_results}
Built on a shared DP backbone under matched training and evaluation protocols, we evaluate No-Force, MLP Encoding, Temporal Encoding, Contact Gating, and MoE Fusion, with all four force-aware variants receiving identical multi-step wrench histories. As summarized in Table~\ref{tab:main_success}, MoE Fusion achieves the highest mean success rate of 51.75\%, outperforming No-Force at 19.75\% and the runner-up Temporal Encoding at 40.75\%, while ranking first across all four contact-process diagnostics to demonstrate superior task completion and interaction quality. Furthermore, paired evaluation reveals critical trade-offs that success rates alone overlook. On Planar Erasing, MLP Encoding reaches a higher success rate of 41\% than MoE Fusion at 30\%, yet incurs a substantially higher damage rate of 34\% compared with 25\% for MoE Fusion. These contrasting success--damage profiles underscore the value of ForceLab's process diagnostics in exposing hidden physical interaction costs and enabling a more comprehensive comparison of force-integration designs.

\subsection{Force/Torque History}
\label{sec:force_history_results}
\label{sec:temporal_ablation}
We fix MoE Fusion on the DP backbone and evaluate multi-step force/torque inputs with $H>1$, denoted as Multi-Step MoE, against single-step instantaneous inputs with $H=1$, denoted as Single-Step MoE, across all eight tasks. As shown in Table~\ref{tab:benchmark_results}, Multi-Step MoE achieves a 52.38\% average success rate across all eight tasks, substantially outperforming Single-Step MoE at 40.88\% and improving on seven of the eight tasks. These gains are most pronounced in tasks requiring temporal trend tracking, boosting success from 12\% to 42\% on Curved-Surface Erasing and from 23\% to 44\% on Can Uprighting, as a historical wrench window helps distinguish sustained contact resistance and curvature-induced drift from transient noise. Meanwhile, Multi-Step MoE attains 49\% compared to 69\% for Single-Step MoE on Weight Sorting, as single-step inputs suffice for quasi-static gravitational loads whereas multi-step windows introduce temporal lag and inertial fluctuations that disrupt transport trajectory progression or final placement stability. Overall, temporal wrench history proves highly beneficial for dynamic contact-rich manipulation by capturing contact transitions and force evolution trends that single-step measurements cannot resolve.

\subsection{Evaluation on VA and VLA Models}
\label{sec:benchmark_results}
\label{sec:main_results}
To verify the effectiveness of our force-integration architecture across distinct policy paradigms, we evaluate Multi-Step MoE across all eight tasks on the VA policy DP and the pretrained VLA model GR00T N1.7~\cite{grootn17}. As shown in Table~\ref{tab:benchmark_results}, it outperforms the No-Force baseline on every task under matched protocols, raising the average success rate from 28.00\% to 52.38\% on DP and from 15.63\% to 39.13\% on GR00T N1.7. Gains are clearest where vision alone cannot resolve internal resistance or object mass. On Cylindrical Peg Insertion, real-time wrench feedback resolves jamming and lifts success from 18\% to 80\% on DP and from 14\% to 80\% on GR00T N1.7. On Weight Sorting, inferring hidden mass under visual ambiguity raises GR00T N1.7 from 26\% to 70\%. Together, these results demonstrate that our force-integration architecture is effective across both VA and VLA paradigms, bringing substantial gains to both policy families.

\subsection{Contact-Process Diagnostics}
\label{sec:contact_diagnostics_experiment}
To assess physical interaction quality across all eight tasks, we compare Multi-Step MoE with No-Force on the DP backbone, with the task-specific contact-process diagnostics reported in Table~\ref{tab:contact_diagnostics}. Multi-Step MoE improves all eight diagnostics over No-Force by enabling active physical load regulation across diverse contact regimes. In contact sensing, wrench feedback allows the policy to infer hidden object mass under visual ambiguity, raising zone selection accuracy to 98.31\%, as distinguishing visually identical objects relies entirely on proprioceptive load perception. In constrained assembly, real-time reaction forces guide alignment under tight clearances and prevent premature jamming, boosting constrained-ring progress from 49.67\% to 90.33\%. Similarly, in sustained sliding contact, continuous normal-force regulation maintains effective engagement without surface overload, cutting the \textit{Planar Erasing} damage rate from 66.00\% to 25.00\%, while also consistently improving safe lifting and stamping completion. Together, these results demonstrate that incorporating force/torque feedback fundamentally elevates physical interaction quality and safety.

\subsection{Contact-Force Traces}
\label{sec:force_traces}
To examine how force feedback regulates continuous physical interaction over time, Fig.~\ref{fig:force_curves} compares representative contact-force traces of successful DP trajectories across all eight tasks, showing that Multi-Step MoE tracks expert demonstrations much more closely than No-Force. In can uprighting and occluded grasping, it achieves smoother transitions without load spikes, whereas No-Force fights constraints or triggers collision peaks. In stamping and weight sorting, it reaches target plateaus and finishes earlier without hesitation or late fluctuations. In cylindrical peg and USB insertion, it relieves transient peaks and seats workpieces sooner without jamming oscillations or overloads. In planar and curved-surface erasing, it keeps wiping forces within reference bands and unloads earlier, whereas No-Force exceeds overload thresholds and requires repeated re-contact. Overall, multi-step force feedback suppresses transient spikes, stabilizes contact forces within safe bounds, and accelerates recovery and unloading.
\section{Conclusion}

\label{sec:conclusion}

ForceLab provides eight contact-rich manipulation tasks with common multimodal interfaces, matched demonstrations, phase labels, and task-specific diagnostics.
Controlled comparisons reveal how integration designs affect success and contact quality, and how force history affects success.
MoE fusion achieves the highest mean success and best diagnostic scores on four representative tasks; its multi-step configuration improves full-suite success on both DP and GR00T N1.7.
Process diagnostics further demonstrate that integrating force/torque feedback enhances physical interaction quality throughout task execution.
ForceLab offers a reusable testbed for studying force-aware policies across contact conditions.
Future work can extend its common protocol to bimanual and mobile manipulation, examine sensor noise and communication latency, and evaluate physical-robot transfer.

\bibliographystyle{IEEEtran}
\bibliography{reference}
\end{document}